\documentclass[10pt,twocolumn,letterpaper]{article}
\usepackage[pagenumbers]{cvpr}
\usepackage{amsmath,amssymb,graphicx,booktabs,array,multirow}
\usepackage{placeins}
\definecolor{cvprblue}{rgb}{0.21,0.49,0.74}
\usepackage[pagebackref,breaklinks,colorlinks,allcolors=cvprblue]{hyperref}
\usepackage[capitalize]{cleveref}
\newcommand{\email}[1]{\href{mailto:#1}{\texttt{#1}}}
\hypersetup{pdfauthor={Wentao Sun, Yiping Chen, Jingxiang Li, Lingfei Ma, John S. Zelek, Jonathan Li},pdftitle={Look Again: Interactive Gaussian Scene Segmentation with Agent-Guided Correction}}
\newcommand{\G}{\mathcal G}
\newcommand{\V}{\mathcal V}

\newcommand{\ind}{\mathbf 1}
\newcommand{\DesktopThreeD}{95.79}
\newcommand{\DesktopTwoD}{92.28}
\newcommand{\ResidenceThreeD}{93.65}
\newcommand{\ResidenceTwoD}{87.88}

\title{Look Again: Interactive Gaussian Scene Segmentation\\with Agent-Guided Correction}
\author{%
  Wentao Sun\textsuperscript{1}\quad Yiping Chen\textsuperscript{2}\quad
  Jingxiang Li\textsuperscript{1}\quad Lingfei Ma\textsuperscript{3}\quad
  John S. Zelek\textsuperscript{1}\quad Jonathan Li\textsuperscript{3,1}\\[4pt]
  \small\textsuperscript{1}Department of Systems Design Engineering, University of Waterloo, Waterloo, Ontario N2L 3G1, Canada\\
  \small\textsuperscript{2}School of Geospatial Engineering and Science, Sun Yat-Sen University, Zhuhai, Guangdong 519082, China\\
  \small\textsuperscript{3}School of GeoAI and Hinton STAI Institute, East China Normal University, Shanghai 200241, China\\[4pt]
  \footnotesize\email{wentao.sun@uwaterloo.ca}\quad\email{chenyp79@mail.sysu.edu.cn}\quad\email{j3253li@uwaterloo.ca}\\
  \footnotesize\email{l53ma@cufe.edu.cn}\quad\email{jzelek@uwaterloo.ca}\quad\email{junli@uwaterloo.ca}%
}
\begin{document}
\maketitle
\begin{abstract}
Selecting an object in a 3D Gaussian scene requires both a consistent set of primitives and dense masks in every registered image, and correcting that selection requires inspecting the scene from many viewpoints. We present Look Again, an interactive Gaussian segmentation framework in which a learned segmentor and a visual agent operate on one shared primitive target. Frozen DINOv3 descriptors are lifted onto Gaussians and processed by a point transformer with signed click attention. The predicted primitive probabilities are projected into each view and refined by an RGB decoder, so every correction updates the 3D target first and its image masks second. Full-region image supervision and correspondence-restricted consistency train both outputs jointly, and independent class vocabularies extend the same architecture to automatic semantic segmentation. A multimodal agent then reuses the trained network as a tool: it inspects registered views, places clicks grounded to exact Gaussian owners, and decides when to stop, without ground-truth feedback or retraining. The segmentor achieves the highest 3D and 2D instance mIoU among the compared methods on indoor and aerial benchmarks, and the highest 3D IoU on all three semantic benchmarks. From an identical one-click initialization on 78 targets, the agent improves Residence scene-mean 3D and image IoU by 5.07 and 4.94 points, including in views it never observes, while gains on Desktop are smaller.
\end{abstract}

\section{Introduction}
\label{sec:intro}
Objects in reconstructed scenes are rarely understood from a single image: a building can wrap around an occluded courtyard, and a tabletop object can blend into its neighbor. Gaussian splatting~\cite{gs,gs2d} makes such scenes explicit and renderable, providing a natural substrate for persistent object selection. A useful selection has two outputs: the Gaussian primitives that belong to the target and dense masks in the registered images. Both must respond coherently when the target is corrected.

Existing Gaussian segmentation methods offer several ways to select regions~\cite{saga,grouping,clickgaussian,isegman,pointgauss}. We ask a further question: \emph{can a learned scene segmentor support an agent that checks its own selection and corrects it through the same interface?} The difficulty lies in connecting observation to action. A plausible image mask may hide a 3D omission, whereas a sparse primitive projection may identify an object correctly while leaving gaps that do not indicate missing geometry. A controller therefore needs both views of the prediction and a shared spatial target through which its corrections propagate across images.

We address this problem with Look Again (\cref{fig:architecture}). Its foundation is a jointly trained primitive--image segmentor. Gaussian centers and lifted DINOv3 descriptors~\cite{dinov3} provide a point transformer with geometric and appearance context, and signed click attention with exact-anchor supervision conditions this context on the selected instance. The predicted primitive probabilities are gathered through the reconstruction's raster ownership map and decoded together with RGB by a learned image head. A correction thus changes the 3D target first, while image appearance completes its view-specific segmentation. With separate primitive and image vocabularies and optional DINO decoder skips, the same architecture also performs automatic semantic segmentation.

This design makes the trained network usable directly as an interaction tool, with both the segmentor and controller fixed during evaluation. A multimodal controller observes RGB, the projected primitive selection, and the learned image prediction; it can inspect another registered camera, query local geometric support, place a positive or negative click, or finish. Each valid image click is mapped to its exact Gaussian owner and retained as a spatial anchor that conditions all subsequent predictions, including those in other cameras.

We evaluate Look Again in two stages. First, we assess the segmentor with simulated corrective clicks on six Desktop and five Residence scene-held-out folds, and on automatic semantic labeling on ShenzhenU and two UAV domains. Second, we evaluate autonomous correction on 78 targets in nine scenes excluded from controller development. Each episode starts from a supplied GT-derived box and one positive seed; all later actions and the stopping decision rely only on predictions and tool feedback. The agent raises Residence scene-mean 3D/image IoU by 5.07/4.94 percentage points and also improves images it never observes, whereas Desktop, which starts from higher accuracy, shows smaller and less consistent gains.

Our contributions are threefold: (1)~a Gaussian primitive--image segmentation network that couples contextual point prediction to dense RGB refinement through predicted probabilities; (2)~a target-conditioning and learning formulation that combines signed click attention, exact-anchor supervision, full-region image learning, and shared-class consistency, with an optional semantic feature path; and (3)~a view--inspect--correct agent loop built on this learned tool, evaluated with complete-scene, complete-view, and unobserved-view measurements.

\section{Related Work}
\label{sec:related}
\paragraph{Segmentation in radiance and Gaussian representations.}
Language and segmentation fields attach semantics to reconstructed scenes. LERF~\cite{lerf} and SA3D~\cite{sa3d} associate language or image masks with radiance fields, while Feature3DGS~\cite{feature3dgs}, LangSplat~\cite{langsplat}, OpenGaussian~\cite{opengaussian}, and Dr.\ Splat~\cite{drsplat} attach feature or language representations to Gaussian primitives. Gaussian Grouping~\cite{grouping}, SAGA~\cite{saga}, and GARField~\cite{garfield} model object organization or affinity, and OmniSeg3D~\cite{omniseg3d} learns hierarchical group structure. Click-Gaussian~\cite{clickgaussian} supports interactive Gaussian selection, and iSegMan~\cite{isegman} propagates interactions with visibility-based voting over image masks. PointGauss~\cite{pointgauss} treats Gaussian centers as point inputs for multi-object segmentation. Our network also predicts on primitives, but adds a separately supervised dense image decoder driven by the primitive probabilities; both outputs are learned jointly and exposed to the controller.

\paragraph{Point--image learning and target conditioning.}
PointNet~\cite{pointnet}, PointNet++~\cite{pointnetpp}, Point Transformer~\cite{pointtransformer}, and PTv3~\cite{ptv3} provide spatial models for point sets. Image--point transfer appears in 3D-SIS~\cite{sis3d}, OpenScene~\cite{openscene}, and 2DPASS~\cite{pass2d}, and cross-modal objectives support adaptation and semi-supervision~\cite{xmuda,muca}. We use fixed raster ownership to separate full image supervision from the narrower domain of cross-modal agreement. Frozen DINO descriptors~\cite{dino,dinov2,dinov3} supply appearance, and the rough-block and Gaussian-click formulation of CRSNet~\cite{crsnet} motivates our target-conditioned point inputs, to which exact click tokens and an anchor loss add direct conditioning paths. Our RGB/probability decoder combines residual image features~\cite{resnet}, skip decoding~\cite{unet}, and channel attention~\cite{senet}; optional DINO skips add semantic appearance without changing the interactive path.

\paragraph{Agents for visual interaction.}
ReAct~\cite{react} interleaves reasoning with actions and observations, while Visual ChatGPT~\cite{visualchatgpt} and VISPROG~\cite{visprog} compose visual tools. SegAgent~\cite{segagent} learns text-based click trajectories for interactive image segmentation, REALM~\cite{realm} performs reasoning-based Gaussian selection through global-to-local grounding and synthesized close-up views, and a construction-oriented agent combines Gaussian scenes with visual self-correction~\cite{asbuiltagent}. Look Again couples a jointly trained primitive--image segmentor with persistent, owner-grounded click state. Starting from a supplied target initialization, its controller uses both predictions to inspect the selection and correct the same target across cameras.

\section{Method}
\label{sec:method}
\subsection{A Shared Target Across Primitives and Images}
\label{sec:overview}
Let $\G=\{g_i\}_{i=1}^N$ be a fixed Gaussian reconstruction with centers $\mathbf x_i$ and registered RGB views $\{I_v\}_{v\in\V}$. We predict both primitive labels and image masks. For interactive selection, a box $B$ and signed primitive anchors $\mathcal C^+,\mathcal C^-$ identify one target, and both heads predict target versus background. For semantic labeling, spatial windows replace target boxes and clicks are omitted. In both cases, the Gaussian geometry, camera calibration, and reconstruction remain fixed.

\begin{figure*}[t]
\centering
\includegraphics[width=\textwidth]{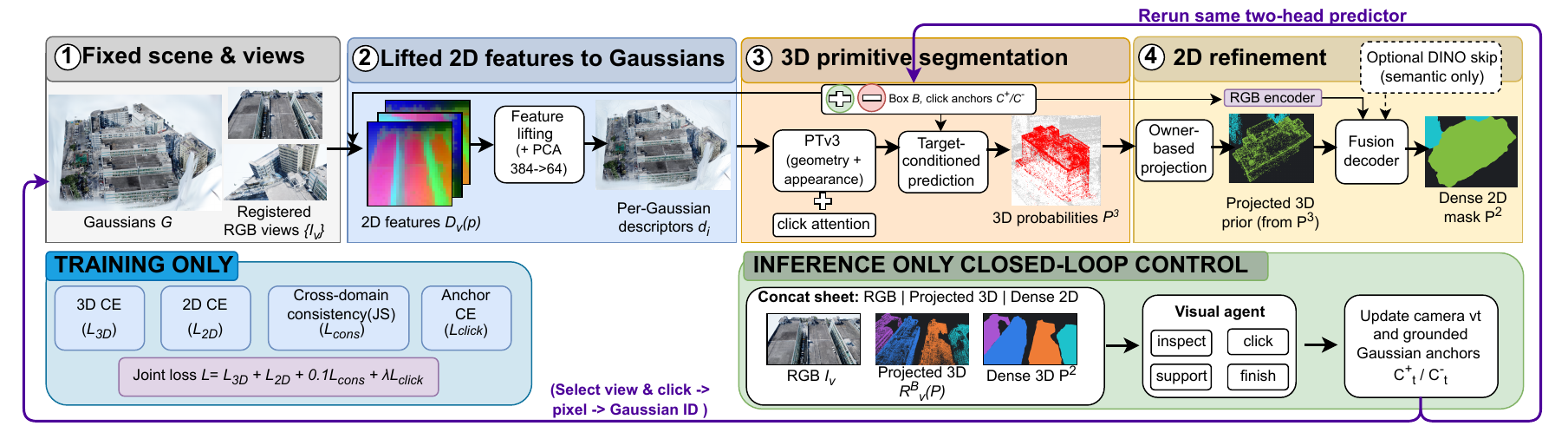}
\caption{\textbf{Overview of Look Again.} The learned segmentor predicts Gaussian labels from lifted descriptors and signed clicks, then projects its probabilities into a dense RGB decoder. Full-region supervision trains the image output, and valid owner correspondences define shared-class agreement. At inference, a fixed visual controller observes RGB and both predictions, inspects registered cameras, and updates primitive-anchored clicks through the same tool. Optional DINO skip inputs are used only in semantic experiments; the interactive and agent checkpoints use RGB/probability decoding.}
\label{fig:architecture}
\end{figure*}

\Cref{fig:architecture} summarizes the information flow. Image descriptors first provide appearance at Gaussian centers; a point network then predicts target-conditioned primitive probabilities, which are projected into the image and refined with RGB. Finally, the trained interactive network is exposed to a controller that updates the anchor sets and the viewing camera.

\subsection{From Image Descriptors to Editable Gaussians}
\label{sec:point}
\paragraph{A common correspondence.}
A modified 2DGS rasterizer~\cite{gs2d} supplies a hard owner map $r_v(p)\in\{1,\ldots,N\}\cup\{\bot\}$ that identifies one original Gaussian at pixel $p$ under the renderer's visibility tests, with $\bot$ denoting missing support. The same ownership is used for feature lifting, probability projection, consistency, and click grounding, so Gaussian IDs retain their meaning across cameras and interaction steps.

Frozen DINOv3 ViT-S/16 descriptors~\cite{dinov3} are extracted at $512\times512$ and aligned with the raster cache. At most 100 randomly selected registered views $\V_s$ per scene contribute to the lifted descriptor
\begin{equation}
 \mathbf d_i=\frac{\sum_{v\in\V_s}\sum_p\ind[r_v(p)=i]D_v(p)}
 {\max(1,\sum_{v\in\V_s}\sum_p\ind[r_v(p)=i])}.
 \label{eq:lift}
\end{equation}
Pixels are weighted equally, so larger visible footprints contribute more samples. An observation flag $o_i$ marks supported primitives; unsupported primitives receive zero descriptors. A single PCA transform~\cite{pca}, fitted only on training-scene patch tokens, compresses the 384 channels to 64 and is shared by the lifted descriptors and the optional image features.

\paragraph{Context without losing primitive identity.}
Visual and geometric embeddings combine the normalized compressed descriptor, coordinates, a position code, and $o_i$ into 64 channels, with visual features gated by $o_i$. Primitives are mean-pooled in quantized voxels and processed by a compact PTv3~\cite{ptv3}. The context gathered back to each original primitive is concatenated with that primitive's pre-pooling embedding; this bypass preserves distinct outputs for Gaussians that share a voxel. A linear projection, LayerNorm, and GELU then produce a 64-channel primitive feature $\mathbf f_i$.

\paragraph{Clicks as spatial anchors.}
Coordinates are normalized by the longest block side. Following Gaussian click encodings~\cite{crsnet}, two channels carry positive and negative support:
\begin{equation}
 c_i^a=\sum_{j\in\mathcal C^a}\exp\!\left[-\frac{\|\tilde{\mathbf x}_i-\tilde{\mathbf x}_j\|^2}{2\sigma^2}\right],
 \quad a\in\{+,-\},\quad\sigma=0.1.
 \label{eq:click}
\end{equation}
These channels enter the geometry embedding. We additionally build a token at each exact click owner from its primitive feature, position, normalized descriptor, and sign. Primitive queries attend to these tokens and a learned null token through four heads; a clipped Gaussian distance bias localizes attention to real clicks, and the null token lets a query suppress the residual. A learned channel gate yields
\begin{equation}
 \mathbf f'_i=\mathbf f_i+\operatorname{sigmoid}(G[\operatorname{LN}(\mathbf f_i),c_i^+,c_i^-])\odot\Delta_i,
 \label{eq:attention}
\end{equation}
where $\Delta_i$ combines the attended tokens and a dense click embedding. A classifier predicts logits $\mathbf z_i^3$ and probabilities $\mathbf P_i^3$. Semantic prediction omits the click channels and attention.

\subsection{From Primitive Probabilities to Dense Image Masks}
\label{sec:image}
\paragraph{Projecting a refinable prediction.}
The image head receives continuous primitive probabilities, which carry the current selection confidence into image refinement. For the current block $B$, let $m_v^B(p)=1$ when the owner of $p$ belongs to $B$. We gather
\begin{equation}
 R_v^B(p)=\begin{cases}\mathbf P^3_{r_v(p)},&m_v^B(p)=1,\\\mathbf0,&\text{otherwise}.\end{cases}
 \label{eq:project}
\end{equation}
Interactive decoding uses the foreground probability as a single channel, whereas semantic decoding uses all primitive-class probabilities. The gather is differentiable with respect to the probabilities while ownership stays fixed.

The image region $Q_v(B)$ encloses the projected corners of the block's bounding box, clipped to the image. Its complete RGB and probability inputs are resized with preserved aspect ratio into a centered $256\times256$ letterbox, using nearest-neighbor resampling for owner indices and labels and bilinear resampling for RGB; padding is ignored. Image supervision covers every valid pixel of this resized region, including pixels with no owner in $B$, which lets the image head learn dense boundaries and fill projection gaps.

\paragraph{Separate encoders for appearance and prior.}
A ResNet50~\cite{resnet} encodes RGB at resolutions $64,32,16,8$. A three-stage probability CNN encodes the zero-filled projected probabilities directly, without an additional validity channel. It produces 128 channels at resolution 32, which are resized to 8 and fused with the RGB bottleneck. A channel-attentive skip decoder~\cite{unet,senet} combines the fused state with RGB features and restores image logits $\mathbf z_v^2$ at resolution 256.

For automatic semantics, an optional path samples PCA-compressed DINO features onto the aligned $32\times32$ and $64\times64$ skip grids and concatenates the normalized descriptors before the corresponding skip embeddings, bypassing the 8-resolution bottleneck. Disabling this path recovers the RGB/probability architecture used for interaction and agent evaluation.

\subsection{Learning Both Outputs with Different Support}
\label{sec:loss}
Primitive and image cross-entropy (CE) losses supervise valid labels in the block and in the full resized image region, respectively. Agreement uses a smaller domain: pixels with an in-block owner, valid labels in both modalities, and supervised classes present in both vocabularies. Let $\mathcal K_3$ and $\mathcal K_2$ be the primitive and image class tables aligned by raw IDs, and $\mathcal K_\cap=\mathcal K_3\cap\mathcal K_2$. At a valid correspondence, consistency compares the conditional distributions
\begin{equation}
 q_c=\frac{P^3_{r_v(p),c}}{\sum_{k\in\mathcal K_\cap}P^3_{r_v(p),k}},\quad
 s_c=\frac{P^2_{v,c}(p)}{\sum_{k\in\mathcal K_\cap}P^2_{v,k}(p)}.
 \label{eq:shared}
\end{equation}
Image-only classes receive image CE supervision outside the shared-class consistency term. Selecting shared logits before the softmax implements this normalization stably, and binary interaction uses its full foreground/background distributions. The agreement loss $L_{\mathrm{cons}}$ is the mean Jensen--Shannon divergence~\cite{jsdivergence} over valid pairs.

To strengthen the response at supplied anchors, $L_{\mathrm{click}}$ applies primitive CE at their exact owners, averaging first within the positive and negative groups and then across nonempty groups and samples. The objective is
\begin{equation}
 L=L_{3D}+L_{2D}+0.1L_{\mathrm{cons}}+\lambda_{\mathrm{click}}L_{\mathrm{click}},
 \label{eq:loss}
\end{equation}
with $\lambda_{\mathrm{click}}=1$ for interaction and 0 for semantics; empty supervision domains contribute zero. Each interactive training sample uses an independently sampled set of signed clicks. Gradients from image CE flow through the projected prior in \cref{eq:project} to train the primitive predictor, and consistency updates both heads. Bounded image microbatches accumulate gradients before a single joint point/image optimizer step.

\subsection{A Visual Agent Acting on the Shared Target}
\label{sec:agent}
At inference, an episode state is $S_t=(B,\mathcal C_t^+,\mathcal C_t^-,v_t,h_t)$, where $h_t$ stores the action history. The trained interactive checkpoint predicts $\mathbf P_t^3$ and the image outputs from this state. The visual controller is model-agnostic decision logic that queries a multimodal large language model at each step. Its observation consists of a fixed-format contact sheet of RGB, projected 3D, and learned 2D predictions, together with camera identifiers, its history, and tool feedback. GT masks, target instance IDs, and evaluation scores are withheld, and the ordinary controller selects views directly from this visual context without uncertainty or coverage tables.

The controller returns one structured action per step: \texttt{inspect} requests a registered camera, \texttt{click} specifies a pixel and sign, \texttt{support} queries available owners around a pixel, and \texttt{finish} ends the episode. A click at $(v,p)$ is accepted only if $r_v(p)$ is valid, lies inside $B$, and is not already anchored; its exact owner is then added to $\mathcal C^+$ or $\mathcal C^-$, and both predictions are updated. The support query uses raster ownership to return nearby eligible coordinates, which require a separate click action for selection. Both operations ground image decisions in the reconstruction's persistent primitive IDs.

Each target has a fixed pool $O$ of at most eight geometrically eligible registered cameras. The first camera favors a visible initial seed, and later cameras are chosen by the agent. Cameras outside the pool form $R=\V\setminus O$ and are withheld from the controller. An episode permits at most 20 clicks including initialization, 40 controller calls, 60 image presentations, and 8 support queries. Invalid actions consume calls, unsupported clicks leave the state unchanged, and no undo or contradictory anchor is available. The controller's finish action and the episode budgets determine termination. Evaluation labels are opened after all sessions close to score their final predictions.

\section{Experiments}
\label{sec:experiments}
We first evaluate the learned segmentor under simulated interaction and automatic semantics, and then the agent that uses it. Because prompts, selection rules, and aggregation differ across these settings, their scores are reported separately.

\subsection{Experimental Setup}
\label{sec:setup}
\subsubsection{Datasets}
We use three subsets of the SplatSeg-360 benchmark introduced by PointGauss~\cite{pointgauss}. DesktopObjects360 (Desktop) contains six indoor tabletop scenes with 56 object instances, and Residence360 (Residence) contains five aerial residential scenes with 35 building instances in our updated annotations. Both provide registered images with 2D instance masks and instance labels on Gaussian primitives; we evaluate all 3,364 Desktop and 389 Residence images. Campus360, derived from the Shenzhen University region, supplies urban semantic scenes with aligned 2D masks and primitive labels~\cite{pointgauss}. We use its 11 locally available scenes as ShenzhenU and evaluate scene10/11 on all 41/36 images. As a second aerial domain, we convert the HKairport and HKisland sequences of UAVScenes~\cite{uavscenes} into annotated Gaussian scenes; each domain has seven sequences, and its 300-image Evening sequence is evaluated in full.

\subsubsection{Training}
All segmentors are trained on one NVIDIA RTX 4090 (24\,GB) with AdamW~\cite{adamw}, an initial learning rate of $10^{-3}$, and seed 42. At most 100 registered images per scene are used for descriptor lifting and view sampling, while every registered image is retained for final 2D evaluation. Desktop and Residence use leave-one-scene-out training, with five and four training scenes per held-out model, respectively. Interactive models train for 20 epochs with primitive/image batch sizes of 4/4; each target contributes ten sampled whole-object blocks per epoch, each paired with one visible view and signed clicks. We evaluate the last checkpoint with up to 20 GT-simulated corrective clicks. Residence uses the revised, aligned 2D/3D annotations, with raw IDs 0/1 treated as background.

For automatic semantics, checkpoint selection and full-scene scoring use the same evaluation scenes. ShenzhenU trains on scene1--8 and scene12 (scene9 is unavailable), with scene10/11 used for validation and evaluation. HKairport and HKisland are each trained on six sequences, with the Evening sequence used for validation and evaluation. Semantic models train for 100 epochs with 32/64-resolution DINO skip features and primitive/image batch sizes of 12/12 on ShenzhenU and 32/32 on UAV. From epoch 21 onward, fixed sampled block/ROI validation selects the checkpoint at epochs 70, 63, and 27, respectively.

\subsubsection{Metrics}
We measure overlap with intersection over union (IoU) in both spaces. For interactive segmentation, competing instance predictions are merged in 3D, and foreground-instance IoU is averaged within each scene and then equally across scenes. In 2D, intersections and unions are pooled over all registered views of a target before the same averaging. The number of clicks (NoC) at IoU 0.85/0.90 measures the interaction needed to reach a given quality. Agent correction is evaluated on each target as an independent binary selection, using paired before/after IoU over the full scene and registered views, including those withheld from the controller.

For ShenzhenU, building IoU isolates the foreground class after mapping raw label 2 to building and 0/1 to other. On UAV, raw label 0 is excluded from training and evaluation in both branches; micro-IoU pools valid-class counts, whereas class mIoU weights each present class equally, and we report both because frequent classes can dominate the pooled score. The 3D and 2D vocabularies are independent, and HKisland includes an image-only class.

\subsection{Evaluating the Joint Segmentor}
\label{sec:tool-results}
\subsubsection{Interactive Instance Segmentation}
We evaluate interactive selection on all six Desktop and five Residence scenes. PointGauss~\cite{pointgauss}, which uses the same final instance metric, serves as the supervised point-based Gaussian reference. Locally run baselines cover graph-cut selection (GaussianCut~\cite{gaussiancut}), click conditioning (Click-Gaussian~\cite{clickgaussian}), mask-to-Gaussian assignment (FlashSplat~\cite{flashsplat}), interactive propagation (iSegMan~\cite{isegman}), feature lifting (LUDVIG~\cite{ludvig}), identity grouping (Gaussian Grouping~\cite{grouping}), and cross-view tracing (Trace3D~\cite{trace3d}). Our method uses GT-derived coarse boxes and up to 20 simulated corrective clicks, whereas the local baselines follow their recorded reference-view click/mask protocols and method-specific inputs. Their native 3DGS predictions are transferred to the annotated Gaussian support in both nearest-point directions before 3D instance IoU is computed; 2D IoU uses all registered views.

\begin{table}[t]
\centering
\caption{\textbf{Interactive instance segmentation.} Scene-mean foreground instance mIoU(\%) on Desktop and Residence; 2D scores use all registered views. PointGauss is a published supervised result with the same final metric but a different training split. The seven local baselines use native 3DGS and bidirectional 3D point transfer; our scene-held-out model predicts on annotated 2DGS primitives.}
\label{tab:tool}
\small
\setlength{\tabcolsep}{5pt}
\begin{tabular}{@{}lrrrr@{}}\toprule
 & \multicolumn{2}{c}{Desktop} & \multicolumn{2}{c}{Residence} \\\cmidrule(lr){2-3}\cmidrule(l){4-5}
Method & 3D & 2D & 3D & 2D \\\midrule
\textbf{Ours} & \textbf{\DesktopThreeD} & \textbf{\DesktopTwoD} & \textbf{\ResidenceThreeD} & \textbf{\ResidenceTwoD} \\
PointGauss~\cite{pointgauss} & 76.98 & 87.19 & 89.17 & 81.24 \\\midrule
GaussianCut & 88.14 & 81.92 & 8.99 & 10.46 \\
Click-Gaussian & 82.01 & 78.57 & 54.08 & 51.49 \\
FlashSplat & 74.83 & 89.42 & 38.75 & 43.30 \\
iSegMan & 60.16 & 73.71 & 24.86 & 25.99 \\
LUDVIG & 74.19 & 82.97 & 50.68 & 49.40 \\
Gaussian Grouping & 67.92 & 79.07 & 27.39 & 33.79 \\
Trace3D & 83.29 & 89.35 & 60.22 & 64.30 \\
\bottomrule

\end{tabular}
\end{table}

\Cref{tab:tool} compares complete segmentation systems under their respective supervision and Gaussian representations. The joint segmentor reaches 95.79\%/92.28\% 3D/2D mIoU on Desktop and 93.65\%/87.88\% on Residence, the best results in every column. PointGauss, which also learns from scene annotations, reports 76.98\%/87.19\% and 89.17\%/81.24\% under the same metric. Among the local baselines, GaussianCut has the highest Desktop 3D score (88.14\%), FlashSplat and Trace3D approach 89.4\% in Desktop 2D, and Trace3D is the strongest on Residence (60.22\%/64.30\%).

\begin{figure*}[t]
\centering
\includegraphics[width=.96\textwidth]{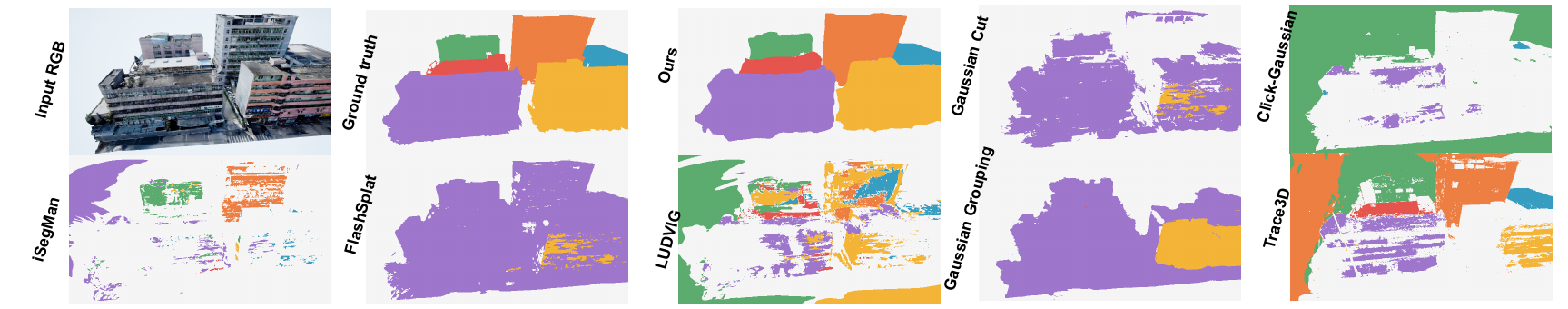}
\caption{\textbf{Qualitative comparison} on Residence scene3 (frame 52) for methods with available per-view predictions. All panels show the same registered view. Colors consistently identify scene instances; gray denotes background. Our 20-click prediction preserves the visible buildings and their boundaries, while several baselines leave regions unlabeled or fragment instances.}
\label{fig:instance-comparison}
\end{figure*}

\Cref{fig:instance-comparison} illustrates the Residence gap on a single view using the available per-view outputs; the PointGauss comparison uses published aggregate scores. Our prediction recovers each building with boundaries close to the ground truth. GaussianCut, FlashSplat, and Gaussian Grouping mainly capture the large foreground buildings and miss smaller ones behind them; iSegMan and LUDVIG produce sparse, fragmented masks; and Click-Gaussian and Trace3D spread instance labels into the sky and ground.

\subsubsection{Automatic Semantic Segmentation}
For semantic labeling, the click channels are unused: the point network predicts primitive classes whose projected probabilities guide the RGB decoder, and optional DINO skips supply image semantics at two resolutions. PointGauss~\cite{pointgauss} serves as the supervised Gaussian reference; we evaluate it on pooled ShenzhenU scene10/11 and, through a local XYZ-only adaptation, on the two UAV domains, scoring primitives on the annotated 2DGS support and rendering images. We also compare with adapted LUDVIG~\cite{ludvig}, which lifts source-trained image evidence to Gaussian features, and Gaussian Grouping~\cite{grouping}, which learns identities from source-trained pseudo masks; both use native 3DGS with bidirectional point transfer for 3D scoring. ShenzhenU reports building-versus-background IoU pooled over scene10/11, and HKairport/HKisland report valid-class micro-IoU over all 300 Evening images, ignoring raw class 0.

\begin{table}[t]
\centering
\caption{\textbf{Automatic semantic segmentation} (\%, best per row in bold). ShenzhenU (SZU) reports building IoU pooled over scene10/11; HKairport/HKisland report valid-class micro-IoU on all 300 Evening images. UAV PointGauss uses a local XYZ-only adaptation with its original image output. GG: Gaussian Grouping. Our checkpoints are selected by sampled validation on the evaluation scenes.}
\label{tab:semantic}
\small
\setlength{\tabcolsep}{5pt}
\begin{tabular}{@{}lrrrr@{}}\toprule
Scene & Ours & PointGauss & LUDVIG & GG \\\midrule
\multicolumn{5}{@{}l}{\emph{3D IoU}} \\
SZU pooled  & \textbf{91.87} & 37.56              & 82.02 & 77.85 \\
HKairport   & \textbf{87.50} & 84.71              & 64.05 & 52.41 \\
HKisland    & \textbf{74.42} & 66.82              & 8.76  & 13.43 \\\midrule
\multicolumn{5}{@{}l}{\emph{2D IoU}} \\
SZU pooled  & \textbf{85.22} & 24.92              & 84.57 & 80.48 \\
HKairport   & 93.93          & 6.22               & 87.92 & \textbf{94.90} \\
HKisland    & 94.80          & 1.76               & 89.13 & \textbf{95.04} \\\bottomrule
\end{tabular}
\end{table}

As shown in \cref{tab:semantic}, our pooled ShenzhenU building IoU is 91.87\%/85.22\% in 3D/2D, ahead of LUDVIG (82.02\%/84.57\%), Gaussian Grouping (77.85\%/80.48\%), and PointGauss (37.56\%/24.92\%). On UAV, our 3D micro-IoU exceeds the local PointGauss adaptation by 2.79 points on HKairport and 7.60 points on HKisland. PointGauss's original image export reaches only 6.22\% and 1.76\% 2D micro-IoU despite much higher 3D scores, revealing a marked 3D-to-2D gap in this adaptation. Gaussian Grouping slightly exceeds our 2D score on both UAV domains (94.90\% \vs 93.93\% and 95.04\% \vs 94.80\%). Our class-mean 3D/2D IoUs of 22.95\%/40.29\% on HKairport and 29.66\%/51.69\% on HKisland expose the class imbalance behind micro-IoU.

\subsection{Can the Agent Correct the Same Target?}
\label{sec:agent-results}
We ask whether agent decisions improve both the 3D target and its masks in cameras the agent never inspects. The segmentor is fixed, and every episode is compared with its identical one-click initialization, B0. Both receive a GT-derived coarse box and one positive seed; all subsequent corrections and the stopping decision are made without GT masks or IoU feedback. Desk6 and Residence scene4 serve as controller development scenes. Formal evaluation covers 49 targets in Desktop desk1--5 and 29 in Residence scene1/2/3/5, each run once with our visual controller driven by GPT (\texttt{gpt-6.1-sol}, medium reasoning effort). For these single-run trajectories, paired scene-and-target bootstrap intervals quantify variation across scenes and targets. We score each trajectory's final independent-target 3D IoU on the full scene and pool 2D IoU over all registered views; the cameras outside each target's candidate pool define the unobserved set $R$.

\begin{table}[!t]
\centering
\caption{\textbf{Autonomous correction with the fixed learned tool.} Scene-balanced IoU(\%) over 78 independent binary target selections and 3479 registered views. B0 and Agent share a supplied GT box and one initial seed. Later Agent clicks/stopping are GT-free. $R$ contains registered cameras withheld from the controller. Gains and 95\% paired bootstrap intervals are in percentage points.}
\label{tab:agent}
\small
\setlength{\tabcolsep}{4pt}
\begin{tabular}{@{}lrrl@{}}\toprule
Output & B0 & Agent & Gain [95\% interval] \\\midrule
\multicolumn{4}{@{}l}{\emph{Desktop}} \\
3D            & 92.34 & \textbf{93.82} & $+1.48$ [$-0.01$, 4.39] \\
2D, all views & 88.75 & \textbf{89.46} & $+0.71$ [$-2.17$, 3.60] \\
2D, fixed $R$ & 88.76 & \textbf{89.47} & $+0.71$ [$-2.17$, 3.60] \\\midrule
\multicolumn{4}{@{}l}{\emph{Residence}} \\
3D            & 81.80 & \textbf{86.87} & $+5.07$ [1.16, 11.72] \\
2D, all views & 77.51 & \textbf{82.45} & $+4.94$ [1.21, 10.94] \\
2D, fixed $R$ & 77.45 & \textbf{82.42} & $+4.97$ [1.22, 10.97] \\\bottomrule
\end{tabular}
\end{table}

\begin{figure*}[!t]
\centering
\includegraphics[width=\textwidth]{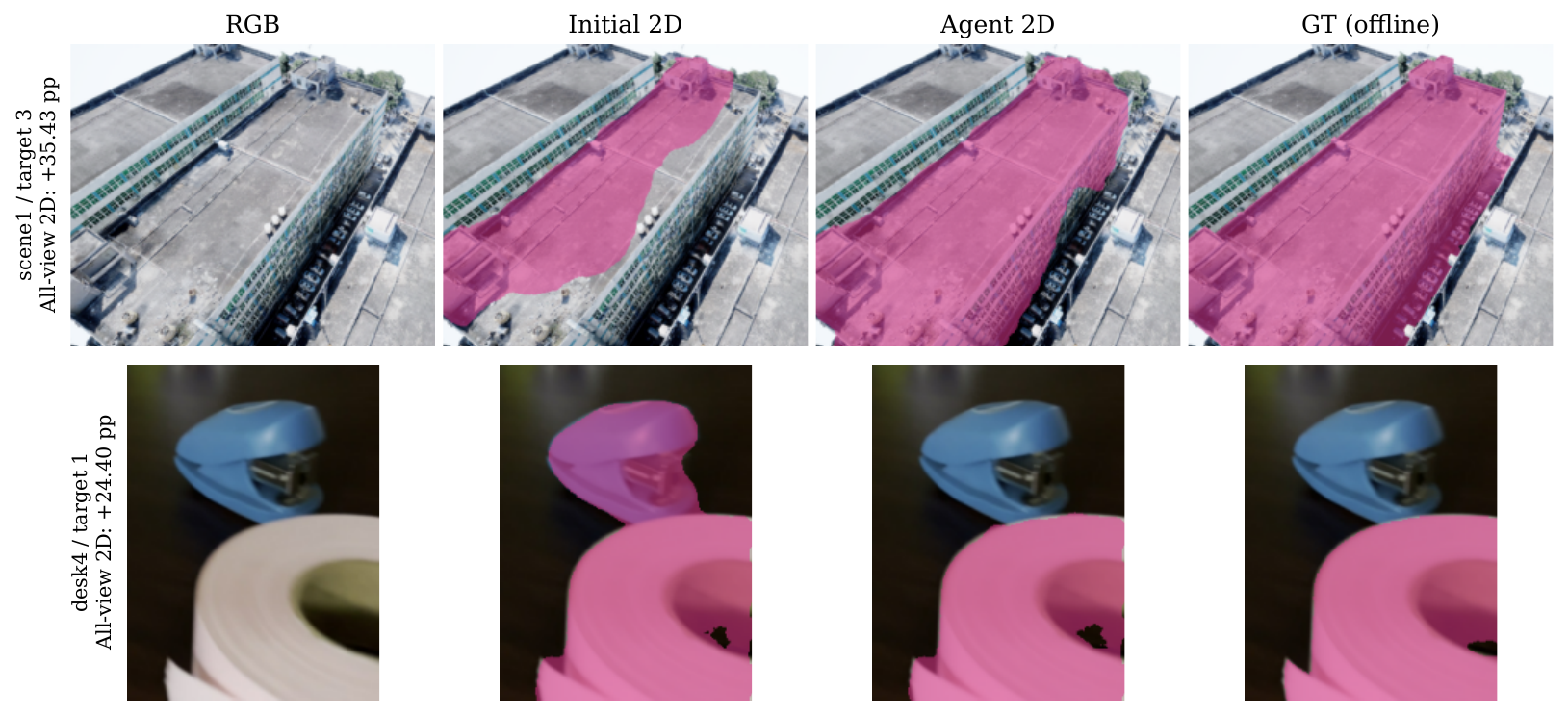}
\caption{\textbf{Agent corrections on cameras outside the agent's candidate pool.} Each row shows the same registered view and display crop before and after the interaction. The first example comes from Residence scene1/target3. The second shows Desktop desk4/target1 in view 0480: the initial prediction wrongly includes a stapler, and the correction removes this region, raising the target's 3D/2D IoU by 19.23/24.40 points. Masks are saved network outputs, and GT is used only for this offline visualization and scoring.}
\label{fig:agent-examples}
\end{figure*}

As shown in \cref{tab:agent}, the agent raises Residence 3D IoU from 81.80\% to 86.87\% and all-view 2D IoU from 77.51\% to 82.45\%. IoU on the unobserved set $R$ rises by 4.97 points, showing that image-guided actions improve masks beyond the cameras presented to the controller. Scene1 contributes the largest Residence gain (12.76 points in 3D and 11.73 in 2D). Desktop improves by 1.48 points in 3D and 0.71 in 2D, but its confidence intervals cross zero, and most gains are concentrated in desk2 and desk4. \Cref{fig:agent-examples} shows corrections in cameras the controller never inspected; in desk4/target1, the agent removes a wrongly selected stapler, improving the target's 3D and 2D IoU by 19.23 and 24.40 points.

At a 3D IoU threshold of 0.9, the agent repairs 1/9 initially unsuccessful Desktop targets and 3/15 Residence targets while keeping all 54 initially successful targets above the threshold; at 0.85, one Residence target loses its initial success. Across the 78 targets, 3D IoU improves for 29, degrades for 12, and is unchanged for 37; the image counts are also 29/12/37, although the affected targets need not coincide. The agent makes 8.19 calls per target (639 in total).

\paragraph{Choice of language model.}
To assess the choice of reasoning backend, we keep the controller logic, segmentor checkpoints, B0 predictions, and 78 targets fixed and replace GPT with DeepSeek, Claude Sonnet 5.5, or Gemini 3.8 Flash (\cref{tab:agent-cross-provider}). Each backend includes its model and adapter-specific prompt and response handling.

\begin{table}[t]
\centering
\caption{\textbf{Sensitivity to the controller's language model.} Final scene-balanced IoU(\%) and change from the common B0 (points). All runs share the controller logic, checkpoints, and initial prompt; adapter prompts differ.}
\label{tab:agent-cross-provider}
\small
\setlength{\tabcolsep}{5pt}
\begin{tabular}{@{}lrrrr@{}}\toprule
 & \multicolumn{2}{c}{Final} & \multicolumn{2}{c}{Change} \\\cmidrule(lr){2-3}\cmidrule(l){4-5}
Model & 3D & 2D & $\Delta$3D & $\Delta$2D \\\midrule
\multicolumn{5}{@{}l}{\emph{Desktop}} \\
GPT        & \textbf{93.82} & \textbf{89.46} & \textbf{+1.48} & \textbf{+0.71} \\
DeepSeek   & 92.34 & 88.75 & $+0.00$ & $+0.00$ \\
Claude     & 92.44 & 88.76 & $+0.10$ & $+0.01$ \\
Gemini 3.8 & 93.33 & 88.24 & $+0.98$ & $-0.52$ \\\midrule
\multicolumn{5}{@{}l}{\emph{Residence}} \\
GPT        & \textbf{86.87} & \textbf{82.45} & \textbf{+5.07} & \textbf{+4.94} \\
DeepSeek   & 81.80 & 77.51 & $-0.00$ & $+0.00$ \\
Claude     & 81.73 & 77.48 & $-0.07$ & $-0.03$ \\
Gemini 3.8 & 82.19 & 78.23 & $+0.39$ & $+0.72$ \\\bottomrule
\end{tabular}
\end{table}

GPT yields the largest gains in this set. DeepSeek produces virtually no change, and Claude changes few targets, with slightly lower Residence scores. Gemini improves Desktop 3D by 0.98 points but lowers its 2D IoU by 0.52 points, and gains 0.39/0.72 points in 3D/2D on Residence. These configurations produce different correction behavior through the same segmentation tool and action interface.

\paragraph{When further interaction hurts.}
\label{sec:failure}
The image head can amplify small changes in its 3D probability input. In desk5, 3D IoU changes only from 98.16\% to 98.14\%, yet 2D IoU drops from 93.48\% to 90.21\%, with one target accounting for most of the decline. Its thresholded primitive selection barely changes, but the continuous probabilities fed to the learned decoder still alter the image masks.

\subsection{Ablation Studies}
\label{sec:ablation}
We remove one component at a time to examine the sources of image semantics, spatial guidance, and click conditioning (\cref{tab:ablation}). ShenzhenU uses pooled building IoU over scene10/11, and Residence scene4 uses merged-instance 3D mIoU and all-view 2D mIoU after up to 20 simulated clicks. Each ablation is compared with the full model of its block.

\begin{table}[t]
\centering
\small
\caption{\textbf{Component ablations} (\%). Each row changes one factor relative to the full model within its dataset block; $\Delta$ gives the change from that full model in percentage points. ShenzhenU scores are validation-selected on scene10/11; Residence scores use the held-out scene4 and all 68 registered images. The Residence no-consistency entry is the separately completed seed-42 rerun.}
\label{tab:ablation}
\setlength{\tabcolsep}{4pt}
\begin{tabular}{@{}lrrrr@{}}\toprule
Configuration & 3D & $\Delta$ & 2D & $\Delta$ \\\midrule
\multicolumn{5}{@{}l}{\emph{ShenzhenU: building IoU}}\\
Full model             & 91.87 & --      & 85.22 & --       \\
w/o 2D DINO skips      & 91.62 & $-0.25$ & 75.53 & $-9.69$  \\
w/o projected 3D prior & 90.69 & $-1.18$ & 84.92 & $-0.30$  \\
w/o consistency loss   & 91.02 & $-0.85$ & 84.43 & $-0.79$  \\\midrule
\multicolumn{5}{@{}l}{\emph{Residence scene4: instance mIoU}}\\
Full model             & 94.62 & --      & 85.57 & --       \\
w/o click attention    & 93.02 & $-1.60$ & 83.22 & $-2.35$  \\
w/o click loss         & 87.94 & $-6.68$ & 79.84 & $-5.73$  \\
w/o projected 3D prior & 94.04 & $-0.58$ & 18.09 & $-67.48$ \\
w/o consistency loss   & 94.70 & $+0.08$ & 85.36 & $-0.21$  \\\bottomrule
\end{tabular}
\end{table}

Removing the 2D DINO skips on ShenzhenU lowers image building IoU by 9.69 points while changing 3D IoU by only 0.25 points; since the lifted 3D descriptors remain active, this isolates the image skip path. Removing the projected prior has a smaller effect on ShenzhenU (0.30 points in 2D), where the decoder still receives RGB and DINO features. On Residence scene4, however, the same ablation reduces 2D mIoU from 85.57\% to 18.09\%, showing that the interactive decoder depends strongly on the projected 3D prediction.

Click supervision also matters for the shared prediction: removing the click loss lowers Residence 3D/2D mIoU by 6.68/5.73 points, and removing click attention lowers them by 1.60/2.35 points. The consistency term has smaller, task-dependent effects; its removal reduces ShenzhenU 3D/2D building IoU by 0.85/0.79 points, whereas the Residence scene4 run changes by $+0.08$/$-0.21$ points.

\section{Conclusion}
\label{sec:conclusion}
We presented Look Again, which couples Gaussian segmentation with agent-guided correction through a single shared target. Click-conditioned point context defines the target on Gaussian primitives, while probability projection and RGB decoding turn it into dense image masks; independent class heads with shared-class agreement extend the same model to automatic semantics. The joint segmentor attains the highest 3D and 2D instance mIoU among the compared methods on both indoor objects and aerial buildings. A visual agent that calls it as a tool improves residential-building selection, including in cameras it never observes, without ground-truth feedback or retraining.

\paragraph{Limitations.}
The agent's gains are conditional: they are small and statistically uncertain on Desktop, depend strongly on the language model driving the controller, and the learned image head can degrade the masks of an already accurate primitive selection. Hard raster ownership and the low-resolution prior encoder may contribute to such errors. Our evaluation covers correction after a supplied box and seed; autonomous target discovery, studies with human users, and matched reruns of other agent systems remain future work. Semantic checkpoints are selected on the evaluation scenes, so broader cross-scene validation is also needed.

\section*{LLM Usage Statement}
During manuscript preparation, we used OpenAI Codex solely to polish the language. The method and experimental design were developed by the authors, and the datasets are based on real data rather than AI-generated content. In the experiments, GPT, DeepSeek, Claude, and Gemini were evaluated as the language models behind our visual controller, as described in \cref{sec:agent-results}.
{\small
\bibliographystyle{ieeenat_fullname}
\bibliography{references}
}
\end{document}